\documentclass[10pt]{article}

\usepackage{graphicx}
\usepackage{tabularx}
\usepackage{booktabs}
\usepackage{multirow}
\usepackage[top=1in, bottom=1in, left=0.6in, right=0.6in]{geometry}
\usepackage[round,authoryear]{natbib}
\usepackage[colorlinks=true, linkcolor=blue, citecolor=red, urlcolor=blue]{hyperref}
\usepackage{setspace}
\usepackage{stfloats} 
\usepackage{lmodern}
\usepackage{microtype}
\usepackage{multicol}
\usepackage{float}
\usepackage{fontspec}
\usepackage{polyglossia}
\usepackage{amsmath}

\setmainlanguage{english}
\setotherlanguage{arabic}

\newfontfamily\arabicfont[Script=Arabic]{Amiri-Regular.ttf}

\date{}
\title{TARJMAN: An Algerian Dialect to Modern Standard Arabic Translation Corpus and Models}
\author{%
\begin{tabular}{p{0.9\linewidth}}
\centering
\small
\textbf{Soumia Bouyahiaoui$^{*}$ \quad Nesrine Abdelhak$^{*}$ \quad Isra Benchoufi$^{*}$ 
\\
\quad Bouchra Manar Benkehil$^{*}$ \quad Nihal Hocine$^{*}$} \\
\small
National Higher School of Artificial Intelligence, Algiers, Algeria \\
\small
\texttt{\{soumia.bouyahiaoui, nesrine.abdelhak, isra.benchoufi, bouchra.benkehil, nihal.hocine\}@ensia.edu.dz}\\
$^{*}$ Equal contribution.
\end{tabular}
}

\begin{document}
\maketitle

\begin{abstract}
\noindent
Algerian Arabic (Darija) is widely spoken but has few parallel resources linking it to Modern Standard Arabic (MSA), which limits machine translation and access to formal content for its speakers. We present TARJMAN, a parallel corpus of 35,287 Darija-MSA sentence pairs (206,670 Darija and 214,617 MSA whitespace tokens, with short sentences of about six tokens on average). The pairs come from a crowdsourcing platform, public online text, existing academic resources, and translations produced by the authors; about 90\% of them are human-translated. Because Darija is often written in Arabizi, we transliterate it into Arabic script and normalize the text, and we examine the effect of two normalization steps on a 5,000-pair subset. We fine-tune four models for Darija$\rightarrow$MSA translation on an 80/10/10 split: AraT5, Adab, Qwen2-7B-Instruct, and Llama-3.2-3B-Instruct. AraT5 obtains the highest scores on the test set (BLEU 18.07, ChrF 40.31, ChrF++ 37.95), and Adab is very close (BLEU 17.81, ChrF 40.18, ChrF++ 37.94), while the two general-purpose LLMs score much lower (BLEU 3.35 and 4.37). The corpus is publicly released under the CC BY-NC 4.0 license at \url{https://huggingface.co/datasets/TarjmanTeam/Tarjman_corpus}.

\vspace{\baselineskip}
\end{abstract}

\begin{multicols}{2}

\section{Introduction}
Algeria has about 46.8 million inhabitants \citep{worldbank2024algeria_pop}, and Algerian Arabic (Darija) is the main spoken variety in everyday life (Section~\ref{sec:language_context}). Unlike Modern Standard Arabic (MSA), the formal language of education and media, Darija has no standard orthography. It is written in Arabic script with inconsistent spelling, or in Latin script and digits (Arabizi, e.g., \textit{``wach rak''} for \textit{``how are you''}) \citep{guellil2017, guellil2018}. It also mixes freely with French, and its vocabulary and spelling vary across regions. These properties make Darija hard for Natural Language Processing (NLP) and for machine translation: the same word can be spelled in many ways, and models built for MSA transfer poorly to it. Translating Darija into MSA is useful for giving speakers access to formal information and for connecting Darija text to MSA tools.

Parallel data for this task is scarce. Existing multi-dialect resources contain only a small Algerian portion: PADIC provides about 6,400 sentences per dialect \citep{PADIC}, and MADAR provides 2,000 sentences for Algiers \citep{bouamor2018madar}. The largest Algerian--MSA corpus we are aware of before this work, AMSAC, contains 14,655 sentence pairs, part of which come from PADIC and MADAR \citep{hiri2021}. Larger dialect--MSA collections, such as Dial2MSA \citep{mubarak2018dial2msa}, cover Maghrebi dialects in general rather than Algerian Darija specifically, and other Algerian resources concern Arabizi transliteration, sentiment, or code-switched speech, without an MSA side (Section~\ref{sec:related_work}).

To address this gap, we present TARJMAN, a corpus of Darija--MSA sentence pairs together with fine-tuned baseline translation models. The corpus is larger than the publicly available Algerian--MSA parallel resources we are aware of, although part of it is built from such resources. Our contributions are:
\begin{enumerate}
\item \textbf{The TARJMAN corpus}: 35,287 Darija--MSA sentence pairs from a crowdsourcing platform, public online text, existing academic resources, and our own translations, about 90\% of them human-translated. The corpus covers everyday sentences, stories, and song lyrics, including Arabizi and French-mixed text, and is released under the CC BY-NC 4.0 license.
\item \textbf{A documented preprocessing pipeline}: we describe the steps used to prepare Darija text (Arabizi-to-Arabic transliteration, removal of diacritics, repeated characters, and punctuation, and letter unification). These steps are standard practice rather than new, so we focus on documenting them and on measuring the effect of two of them on three models (Section~\ref{subsec:preprocessing_validation}).
\item \textbf{Baseline results}: we fine-tune AraT5, Adab, Qwen2-7B-Instruct, and Llama-3.2-3B-Instruct for Darija$\rightarrow$MSA translation and report BLEU, ChrF, and ChrF++ scores that future work can compare against.
\end{enumerate}

The rest of the paper is organized as follows. Section~\ref{sec:language_context} gives the language context in Algeria, and Section~\ref{sec:related_work} reviews related work. Section~\ref{sec:tarjman_corpus} describes the corpus: data collection (\ref{subsec:data_collection}), preprocessing (\ref{subsec:preprocessing}), and corpus statistics (\ref{subsec:results_analysis}). Section~\ref{sec:modeling} presents the baseline models and their results (\ref{subsec:modeling_results}), followed by the conclusion.

\section{Language Context in Algeria}\label{sec:language_context}

Algeria’s linguistic landscape has been profoundly shaped by centuries of invasions, colonization, and ideological shifts. As a result, contemporary Algerians navigate a rich multilingual environment that includes MSA, Darija, Berber (Tamazight), and French, with traces of Spanish, Turkish, and Italian in regional varieties. In this section, we explore the historical, political, educational, and cultural forces that have shaped Algerian Darija, with particular attention to its development as a written and spoken language.

Historically, Algeria was home to diverse Amazigh (Berber) communities whose languages formed the linguistic backbone of pre-Islamic North Africa \citep{chaker1998}. With the Arab-Muslim conquests in the 7th century, Classical Arabic was introduced as the language of Islam and governance. Over time, Arabic and Berber coexisted, often blending at the phonological, lexical, and syntactic levels. This linguistic contact, reinforced by trade, migration, and intermarriage, gradually produced a colloquial form of Arabic—what we now call Algerian Darija.

During the Ottoman rule (1516–1830), Turkish terms entered Algerian dialects, especially in the military, culinary, and administrative lexicons. However, the most significant sociolinguistic transformation occurred under French colonization (1830–1962). The French administration pursued a deliberate policy of linguistic assimilation, aiming to replace Arabic and Berber with French as the language of instruction, governance, and prestige \citep{benrabah1999, grandguillaume1983}. Arabic was removed from formal schooling, and illiteracy in Arabic was institutionalized.

This created a sharp linguistic divide: Arabic was confined to religious, familial, and oral spaces, while French dominated education, media, law, and the job market. Many Algerians became more fluent in French than in MSA, a legacy still visible today. Algerian Darija, meanwhile, evolved as a hybrid spoken variety that incorporated significant French, Berber, Turkish, and Spanish vocabulary, especially in coastal cities like Algiers and Oran \citep{bouamrane1986}.

Following independence in 1962, Algeria launched an ambitious Arabization campaign, aiming to restore Arabic as a symbol of national unity and post-colonial sovereignty. MSA was declared the official language and gradually replaced French in schools, government, and media. This policy, however, was not without resistance or contradictions. Many Algerians remained more comfortable in French, particularly in scientific and technical domains. French retained its elite status, especially in urban and educated circles, while MSA was promoted as the formal marker of Arab-Islamic identity \citep{benrabah2007}.

At the same time, Algerian Darija continued to be used informally across all social classes. Despite its widespread use, it lacked official recognition or standardization. In fact, Arabization policies initially discouraged its use in public life, associating dialects with illiteracy. Nonetheless, Darija remained central to oral communication, music, storytelling, humor, advertising, and later, social media.

A particularly notable transformation occurred in the 1990s and 2000s with the rise of mobile phones, internet access, and digital culture. Algerian youth began to write Darija informally—first in SMS messages, then in online forums and social networks. With Latin-script keyboards more accessible and schooling systems deeply influenced by French, people often used Latin letters and numbers to represent Arabic phonemes (e.g., ``3'' for \textarabic{ع}, ``7'' for \textarabic{ح}). This informal orthography—known as \textit{Arabizi} or \textit{Frarabic}—enabled creative and fast expression, though it remained unstandardized. Others continued to write Darija in Arabic script, particularly in music lyrics, memes, or comics, though with inconsistent spelling conventions due to the lack of codified grammar.

This evolution from oral-only to partially written dialect marks a turning point in Darija’s sociolinguistic status. It is increasingly perceived not only as a spoken register but also as a legitimate means of digital, artistic, and emotional expression. Still, its written forms remain informal, highly variable, and platform-dependent, complicating computational processing and corpus building—issues that our project, TARJMAN, directly addresses.

Another defining feature of Algerian linguistic life is code-switching, particularly between Darija and French, and between Darija and MSA. In casual conversations, it's common for speakers to alternate between French and Arabic mid-sentence or even mid-word—a reflection of Algeria’s complex colonial legacy and its education system. MSA, on the other hand, is often reserved for formal settings like news broadcasts, religious sermons, or political speeches, though code-mixing with Darija is frequent in semi-formal contexts.

Today, Algerian language use is not just a matter of communication but also of identity, ideology, and access. MSA symbolizes national unity and pan-Arab belonging; Berber represents indigenous heritage and cultural revival; French connects to the post-colonial heritage; and Darija—fluid, flexible, and street-rooted—embodies Algerian authenticity and day-to-day life.

\section{Related Work}\label{sec:related_work}
Most Arabic language resources target MSA rather than the dialects.
The Arab world had about 492.6 million inhabitants in 2024~\citep{worldbank2024arabic}.
Yet daily communication in this region relies mostly on regional dialects.
Existing Arabic corpora mainly cover formal domains such as news and politics, for example GlobalPhone~\citep{schultz2002globalphone}, and many are speech collections with MSA transcripts.
They give little support to translation from a dialect into MSA.

\subsection{Dialect-to-MSA Parallel Corpora}
Parallel corpora between Arabic dialects and MSA remain few and small.
\citet{bouamor2014mpca} released 2{,}000 parallel sentences in MSA, English, and five dialects.
These dialects are Egyptian, Tunisian, Jordanian, Palestinian, and Syrian.
The MADAR corpus~\citep{bouamor2018madar} extended this effort to 25 city dialects in the travel domain.
Its CORPUS-25 gives 2{,}000 parallel sentences per city, including Algiers.
Its CORPUS-5 extends five cities to 12{,}000 sentences each, with no Algerian city among them.
\citet{mubarak2018dial2msa} built Dial2MSA from dialectal tweets in four dialects (Egyptian, Maghrebi, Levantine, and Gulf) paired with MSA translations.
Its original verification covered only Egyptian (16{,}355 verified pairs) and Maghrebi (7{,}912 verified pairs)~\citep{khered2025dial2msa}; the Maghrebi part is not specific to Algeria.
\citet{khered2025dial2msa} later added verified translations for the Gulf and Levantine dialects.
The OSACT 2024 shared task also targeted dialect-to-MSA translation directly.
It offered 1{,}001 sentences for fine-tuning and 1{,}888 blind test sentences, covering Gulf, Egyptian, Levantine, Iraqi, and Maghrebi dialects.
On this task, \citet{atwany2024osact} reached a BLEU score of 29.61 by prompting GPT-3.5.

Egyptian Arabic has received more attention, but mostly outside MSA translation.
The CALLHOME Egyptian Arabic transcripts~\citep{gadalla1997callhome} cover telephone conversations.
JANA~\citep{JANA} is a corpus of human--human dialogues in Egyptian dialect.
ArzEn-MultiGenre~\citep{alsabbagh2024arzen} aligns 25{,}557 Egyptian segments with manual English translations.
Its segments come from song lyrics, novels, and TV subtitles.
These Egyptian resources do not provide MSA translations.

Moroccan Darija shares many features with Algerian Darija.
AraT5-Darija-to-MSA~\citep{arat5darija2023} is an AraT5 model fine-tuned to translate Moroccan Darija into MSA.
The model card we consulted does not report the size or the source of its training data.

\subsection{Algerian Dialect Resources}
Algerian Darija has very few parallel resources with MSA.
PADIC~\citep{PADIC} is a multidialect corpus in which each dialect is aligned with MSA.
It includes two Algerian dialects, from Algiers and Annaba.
It also includes Tunisian, Syrian, and Palestinian Arabic.
PADIC contains about 6{,}400 parallel sentences per dialect.
\citet{hiri2021} built AMSAC, a corpus of 14{,}655 Algerian dialect--MSA sentence pairs.
It combines translated Tatoeba sentences and social media text with material from MADAR and PADIC.
We include its data in TARJMAN (Section~\ref{subsec:data_collection}).
\citet{slim2022} study neural machine translation for the low-resource Algerian dialect with a transductive transfer learning strategy.

Other Algerian work deals with Arabizi, the Latin-script writing of Darija.
\citet{guellil2017} proposed a character-level neural transliteration of Arabizi into Arabic script.
They compared it with a statistical transliteration approach.
\citet{guellil2018} later proposed a hybrid method for the same task.
Its rules generate candidate Arabic-script words, and the method then selects the best candidate.

Sentiment analysis has produced further Algerian datasets.
\citet{mazari2022} built a sentiment dataset of 11{,}760 social media comments in Algerian dialect.

Code-switching corpora capture the mixing of Darija with French.
FACST~\citep{djegdjiga-etal-2018-french} contains 7.5 hours of speech from 20 bilingual speakers.
It combines read texts with spontaneous conversations triggered by code-switched questions.
It targets speech and provides no MSA translations.

Monolingual Darija text is also available online.
\citet{kirouane2025algeriandarija} shares about 171{,}000 rows of Algerian Darija text on Hugging Face, with no MSA side.

Existing Algerian resources are therefore either limited in size or lack an MSA side (Table~\ref{tab:related_corpora}).
A larger parallel corpus for Algerian Darija to MSA translation is still needed.
TARJMAN is built to fill this gap.

\begin{table}[H]
\centering
\small
\caption{Existing resources related to Algerian Darija and MSA.}
\label{tab:related_corpora}
\resizebox{\columnwidth}{!}{%
\begin{tabular}{|l|p{3.9cm}|p{3.3cm}|}
\hline
Resource & Content & Size \\
\hline
PADIC \citep{PADIC} & Parallel dialects with MSA, including Algiers and Annaba & About 6,400 sentences per dialect \\
\hline
AMSAC \citep{hiri2021} & Algerian dialect--MSA parallel sentences, partly from MADAR and PADIC & 14,655 pairs \\
\hline
MADAR CORPUS-25 \citep{bouamor2018madar} & Travel-domain parallel sentences, including Algiers & 2,000 sentences per city \\
\hline
Dial2MSA \citep{mubarak2018dial2msa} & Tweets with MSA translations; Maghrebi, not Algerian-specific & 7,912 verified Maghrebi--MSA pairs \\
\hline
\citet{mazari2022} & Sentiment comments, no MSA side & 11,760 comments \\
\hline
FACST \citep{djegdjiga-etal-2018-french} & Code-switched speech, no MSA side & 7.5 hours, 20 speakers \\
\hline
\citet{kirouane2025algeriandarija} & Monolingual Darija text & About 171,000 rows \\
\hline
TARJMAN (this work) & Algerian Darija--MSA parallel sentences & 35,287 pairs \\
\hline
\end{tabular}}
\end{table}

\section{The TARJMAN Corpus}\label{sec:tarjman_corpus}
TARJMAN pairs Algerian Darija sentences with their MSA translations.
This section describes how we built the corpus and reports its statistics.

\subsection{Data Collection}\label{subsec:data_collection}
We built the corpus from several complementary sources.
The main source is a web platform we designed for crowdsourced translation~\citep{tardjman_data_collection_platform}.
On this platform, contributors translate short sentences between Darija and MSA.
The sentences are grouped into themes such as stories, thoughts, and song lyrics.
This grouping aims to cover varied contexts and regional variants across Algeria.
University students and other native speakers contributed the translations.

The source sentences come from public platforms.
They include GitHub repositories~\citep{naous-etal-2020-empathy, touileb_narabizi_sentiment}, social media posts, YouTube song lyrics, and several websites.
We also added pairs from existing resources.
These resources are MADAR~\citep{bouamor2018madar}, PADIC~\citep{PADIC}, Tatoeba~\citep{tiedemann2020tatoeba}, OPUS~\citep{TIEDEMANN12.463}, and Mo3jam~\citep{mo3jam_algerian_dictionary}.
We also included the AMSAC data of \citet{hiri2021}.

Our team translated another part of the corpus manually.
For some of these sentences, ChatGPT produced draft translations.
Native speakers then verified and corrected each draft.
About 90\% of the final pairs are human-translated.
We then removed duplicate pairs and pairs with an empty side.
The final corpus contains 35{,}287 sentence pairs stored in CSV format.
We split it into 80\% for training, 10\% for validation, and 10\% for testing.
The corpus is released under the CC BY-NC 4.0 license at \url{https://huggingface.co/datasets/TarjmanTeam/Tarjman_corpus}.

\subsection{Corpus Statistics}\label{subsec:results_analysis}
Table~\ref{tab:dataset_stats} summarizes the statistics of the collected corpus before the preprocessing steps, with tokens split on whitespace.
The MSA side contains 214{,}617 tokens, and the Darija side contains 206{,}670 tokens.
Darija has the larger vocabulary, with 50{,}675 unique tokens against 43{,}194 for MSA.
Its type-token ratio is also higher, at 0.245 against 0.201 for MSA.
This gap may partly reflect Arabizi forms and non-standard spellings, which are counted as separate tokens in the raw text.
Most sentences in the corpus are short.
The average length is 6.08 tokens in MSA and 5.86 tokens in Darija.
Four-token sentences are the most frequent on both sides.
About 60.4\% of Darija sentences and 56.0\% of MSA sentences have five tokens or fewer.
Only 80 pairs have a side longer than 30 tokens.
Length ranges from 1 to 56 tokens in MSA and from 1 to 52 tokens in Darija.
The mean of the per-pair length ratios of MSA to Darija is 1.13.

\begin{table}[H]
\centering
\caption{TARJMAN corpus statistics (raw text, before preprocessing).}
\label{tab:dataset_stats}
\resizebox{\columnwidth}{!}{%
\begin{tabular}{|l|r|r|}
\hline
\textbf{Metric} & \textbf{MSA} & \textbf{Darija} \\
\hline
Sentence pairs & \multicolumn{2}{c|}{35,287} \\
\hline
Total tokens & 214,617 & 206,670 \\
\hline
Vocabulary size & 43,194 & 50,675 \\
\hline
Type-token ratio & 0.201 & 0.245 \\
\hline
Average sentence length (tokens) & 6.08 & 5.86 \\
\hline
Minimum sentence length (tokens) & 1 & 1 \\
\hline
Maximum sentence length (tokens) & 56 & 52 \\
\hline
Sentences with $\leq$ 5 tokens & 56.0\% & 60.4\% \\
\hline
\end{tabular}}
\end{table}

\subsection{Preprocessing Pipeline}\label{subsec:preprocessing}
Darija text is informal and has no standard spelling.
We applied a preprocessing pipeline to make the corpus clean and consistent.

\subsubsection{Data Review and Cleaning}
All sentence pairs were reviewed by the authors, who are Algerian speakers of Darija but not professional translators or linguists.
Reviewers corrected mistranslations and ambiguous pairs.
They also removed irrelevant content.
Only pairs judged correct and relevant were kept.
No second-reviewer protocol was applied, and no inter-annotator agreement was measured.

\subsubsection{Transliteration}
Many Darija sentences are written in Arabizi.
We converted them into Arabic script with the Babel Street Analytics API~\citep{babelstreetanalytics}.
This step puts the whole corpus in one script and reduces ambiguity.

\subsubsection{Data Normalization}
We then normalized the text to reduce spelling variation.
First, we removed diacritics, since they rarely change the meaning in this context.
Second, we removed leading, trailing, and repeated spaces.
Third, we limited characters repeated for emphasis to two occurrences.
For example, \textarabic{رااائع} becomes \textarabic{راائع}.
Fourth, we removed special characters and punctuation.
Finally, we mapped different forms of the same letter to one form.
For example, \textarabic{أ} and \textarabic{إ} both become \textarabic{ا}.
Table~\ref{tab:preprocessing_steps} shows these steps on a sample sentence; the letter-unification step does not change this sample, so it is not shown.

\end{multicols}
\begin{table}[H]
\caption{Preprocessing steps applied to a sample sentence.}
\label{tab:preprocessing_steps}
\centering
\small
\begin{tabular}{|l|c|c|}
\hline
\textbf{Step} & \textbf{Input Sentence} & \textbf{Output After Step} \\
\hline
1. Input & "\textarabic{سَلااااام} wesh rak? \textarabic{كِيفَك؟}  " & "\textarabic{سَلااااام} wesh rak? \textarabic{كِيفَك؟}  " \\
\hline
2. Transliteration & "\textarabic{سَلااااام} wesh rak? \textarabic{كِيفَك؟} " & "\textarabic{سَلااااام وش راك؟ كِيفَك؟}  " \\
\hline
3. Remove Diacritics & "\textarabic{سَلااااام وش راك؟ كِيفَك؟}  " & "\textarabic{سلااااام وش راك؟ كيفك؟} " \\
\hline
4. Clean Whitespace & " \textarabic{سلااااام وش راك؟ كيفك؟}    " & "\textarabic{سلااااام وش راك؟ كيفك؟}" \\
\hline
5. Reduce Chars & "\textarabic{سلااااام وش راك؟ كيفك؟}" & "\textarabic{سلاام وش راك؟ كيفك؟}" \\
\hline
\end{tabular}
\end{table}
\begin{multicols}{2}

\subsubsection{Preprocessing Validation}\label{subsec:preprocessing_validation}
We tested the effect of two normalization steps on translation quality.
These steps are letter unification and repeated-character reduction.
The test used a subset of 5{,}000 sentence pairs from TARJMAN.
We did not sample this subset at random.
Instead, we selected pairs with repeated characters or with different forms of the same letter.
We prepared three versions of this subset.
The first version applies all preprocessing steps.
The second skips letter unification, noted No-Unif.
The third skips repeated-character reduction, noted No-Repeat.
We fine-tuned Qwen, AraT5, and Llama-3.2-3B-Instruct separately on each version.
Tables~\ref{tab:qwen_preprocessing} to~\ref{tab:llama_preprocessing} report the results.

\begin{table}[H]
\centering
\small
\caption{Preprocessing validation results for Qwen.}
\label{tab:qwen_preprocessing}
\begin{tabular}{|l|c|c|c|}
\hline
\textbf{Metric} & \textbf{All Steps} & \textbf{No-Unif} & \textbf{No-Repeat} \\
\hline
BLEU   & 2.18  & 2.53  & 2.20  \\
ChrF   & 24.17 & 24.20 & 24.21 \\
ChrF++ & 21.98 & 22.21 & 22.03 \\
\hline
\end{tabular}
\end{table}

\begin{table}[H]
\centering
\small
\caption{Preprocessing validation results for AraT5.}
\label{tab:arat5_preprocessing}
\begin{tabular}{|l|c|c|c|}
\hline
\textbf{Metric} & \textbf{All Steps} & \textbf{No-Unif} & \textbf{No-Repeat} \\
\hline
BLEU   & 10.91 & 1.96  & 11.49 \\
ChrF   & 37.19 & 13.27 & 38.27 \\
ChrF++ & 33.83 & 11.45 & 34.87 \\
\hline
\end{tabular}
\end{table}

\begin{table}[H]
\centering
\small
\caption{Preprocessing validation results for Llama-3.2-3B-Instruct.}
\label{tab:llama_preprocessing}
\begin{tabular}{|l|c|c|c|}
\hline
\textbf{Metric} & \textbf{All Steps} & \textbf{No-Unif} & \textbf{No-Repeat} \\
\hline
BLEU   & 3.28  & 5.15  & 2.85  \\
ChrF   & 11.59 & 14.29 & 10.72 \\
ChrF++ & 12.14 & 13.93 & 11.34 \\
\hline
\end{tabular}
\end{table}

The effect of each step depends on the model, and the evidence is mixed.
Letter unification matters most for AraT5.
Without it, AraT5 drops from 10.91 to 1.96 BLEU and from 37.19 to 13.27 ChrF.
We did not investigate the cause of this large drop.
Qwen and Llama, in contrast, score higher without unification.
Llama gains 1.87 BLEU points in this setting.
Qwen changes little, with BLEU varying by less than 0.4 points across the three versions.
Removing repeated-character reduction lowers Llama from 3.28 to 2.85 BLEU, changes Qwen very little, and raises AraT5 by 0.58 BLEU.
All results come from single runs on a subset chosen to contain these phenomena, and because each version is preprocessed differently, scores across versions are not strictly comparable.
The differences should therefore be read as indications, not as proof that a step helps.
We kept both steps in the final pipeline because they are standard normalization operations and the largest effect we observed (unification for AraT5) favors keeping them.

\section{Modeling}\label{sec:modeling}
\subsection{Machine Translation Task Formulation}
We frame dialect-to-standard translation as supervised sequence-to-sequence learning.
Let $D$ be the set of Darija sentences and $A$ the set of MSA sentences.
A translation model $T: D \rightarrow A$ is trained on sentence pairs $(d, m)$, where $d \in D$ is a Darija sentence and $m \in A$ is its reference MSA translation, by minimizing the cross-entropy between the model output and $m$.
At test time, the generated translation $T(d)$ is compared with the reference $m$ using automatic metrics, namely BLEU \citep{papineni2002bleu}, Character F-score (ChrF) \citep{popovic2015chrf}, and ChrF++ \citep{popovic2017chrfpp}, where higher scores mean greater similarity to the reference.

\subsection{Models Explored}
We fine-tuned four models for Darija-to-MSA translation.
Qwen2-7B-Instruct~\citep{qwenmodel} and Llama-3.2-3B-Instruct~\citep{llama323b} are general-purpose instruction-tuned LLMs.
AraT5~\citep{nagoudi2022arat5} and Adab~\citep{adabtranslate2024} are Arabic sequence-to-sequence models.
For AraT5, we started from a public checkpoint already fine-tuned for Moroccan Darija to MSA translation~\citep{arat5darija2023}.
For Adab, we started from AdabTranslate-Darija, a Darija-to-MSA translator that is itself a fine-tuned version of AraBART~\citep{kamaleddine2022arabart}.
The model card of the AraT5 checkpoint does not describe its training data, while the card of AdabTranslate-Darija reports 26,000 Darija--MSA pairs, created through human annotation and augmented with GPT-4, without naming their exact source. Both checkpoints were trained for Darija-to-MSA translation before our fine-tuning.
This gives them a head start over the other two models, which should be kept in mind when comparing results.
We selected publicly available models of these two kinds; we did not evaluate Arabic-centric LLMs such as ALLaM, Jais, Fanar, or Falcon, which we leave for future work.
All models were fine-tuned on the TARJMAN training split and evaluated on the same test split.
The hyperparameters used for each model are listed in Table~\ref{tab:hyperparams}.

\paragraph{Implementation details.}
For Qwen, we used QLoRA (4-bit quantization, rank 16, alpha 16) with the Unsloth library and the TRL \texttt{SFTTrainer}, with an effective batch size of 32 (8 per device with 4 gradient accumulation steps), bf16 mixed precision, and a chat-style prompt that asks the model to act as a translator.
For Llama-3.2-3B-Instruct, we also used Unsloth, with each sample formatted as a conversation in which the Darija sentence is the user message and the MSA translation is the assistant response.
Adab was fine-tuned with the Transformers library with a maximum sequence length of 128 tokens.
AraT5 was fine-tuned in a standard sequence-to-sequence setup with its pre-trained tokenizer.

\begin{table*}[htbp]
\centering
\caption{Summary of fine-tuning hyperparameters for all models.}
\label{tab:hyperparams}
\resizebox{\textwidth}{!}{
\begin{tabular}{|l|c|c|c|c|}
\hline
\textbf{Model} & \textbf{Batch Size} & \textbf{Optimizer} & \textbf{Learning Rate} & \textbf{Epochs} \\
\hline
Qwen2-7B-Instruct & 32 & paged\_adamw\_32bit & 1e-5 & 5 \\
Adab & 8 & AdamW ($\beta_1{=}0.9, \beta_2{=}0.999, \epsilon{=}1e{-8}$) & 3e-5 & 5 \\
Llama-3.2-3B-Instruct & 32 & adamw\_8bit & 2e-4 & 5 \\
AraT5 Darija$\rightarrow$MSA & 8 & adamw\_torch & 2e-5 & 5  \\
\hline
\end{tabular}}
\end{table*}

\subsection{Results and Discussion}\label{subsec:modeling_results}
This section presents the evaluation of our fine-tuned models on the Algerian Darija to MSA translation task.

\subsubsection{Evaluation Metrics}
The evaluation employed three standard automatic metrics:

\begin{itemize}
    \item BLEU~\citep{papineni2002bleu}: measures n-gram precision between generated and reference translations, penalizing short outputs.
    \item ChrF~\citep{popovic2015chrf}: computes character n-gram F-score overlap, making it robust to morphological variations.
    \item ChrF++~\citep{popovic2017chrfpp}: an extension of ChrF that also includes word n-grams.
\end{itemize}

\subsubsection{Performance Analysis}
Table~\ref{tab:results} summarizes the evaluation results on the test set, where higher values indicate better performance.
AraT5 obtained the highest scores, with a BLEU of 18.07, ChrF of 40.31, and ChrF++ of 37.95.
Adab was very close, with a BLEU of 17.81, ChrF of 40.18, and ChrF++ of 37.94.
The differences between the two are small (0.26 BLEU, 0.13 ChrF, and 0.01 ChrF++), and each result comes from a single run, so we regard the two models as comparable.
Both are Arabic sequence-to-sequence models that were already trained for Darija-to-MSA translation before our fine-tuning (Section~\ref{sec:modeling}), which may partly explain their advantage.
Llama-3.2-3B-Instruct and Qwen2-7B-Instruct obtained much lower scores, with BLEU scores of 4.37 and 3.35 and ChrF scores of 18.97 and 23.44, respectively.
Their outputs are often wrong or incomplete (Table~\ref{tab:qualitative_examples}), and Llama-3.2-3B-Instruct returned an empty output for some of the examples shown there.
With our training setup, the general-purpose models are therefore far behind the Arabic sequence-to-sequence models; we did not test whether other training settings would close this gap.

\begin{table}[H]
\centering
\caption{Summary of evaluation results for models trained on the Algerian Darija to MSA translation task. Higher values indicate better performance.}
\label{tab:results}
\resizebox{\columnwidth}{!}{%
\begin{tabular}{|l|c|c|c|}
\hline
\textbf{Model} & \textbf{BLEU $\uparrow$} & \textbf{ChrF $\uparrow$} & \textbf{ChrF++ $\uparrow$} \\
\hline
AraT5 & \textbf{18.07} & \textbf{40.31} & \textbf{37.95} \\
Adab & 17.81 & 40.18 & 37.94 \\
Llama-3.2-3B-Instruct & 4.37 & 18.97 & 16.83 \\
Qwen2-7B-Instruct & 3.35 & 23.44 & 21.18 \\
\hline
\end{tabular}}
\end{table}

Table~\ref{tab:qualitative_examples} presents sample translations produced by the evaluated models.
In these examples, AraT5 and Adab produce outputs closer to the references than Qwen and Llama-3.2, although both also make errors (in the fourth example, Adab renders the hugging as shouting and AraT5 keeps a dialectal verb form).
Qwen and Llama-3.2 produce literal, incorrect, or empty outputs.
These five examples are illustrative and do not replace a human evaluation, which we leave for future work.

\end{multicols}
\begin{table}[H]
\centering
\setlength{\extrarowheight}{2pt}
\caption{Examples of translations from Algerian Darija to MSA by the fine-tuned models. The source sentences are shown as originally entered, before preprocessing; the references and model outputs are shown in normalized form.}
\label{tab:qualitative_examples}
\resizebox{\textwidth}{!}{%
\begin{tabular}{|p{3cm}|p{3cm}|p{3cm}|p{3cm}|p{3cm}|p{3cm}|}
\hline
\textbf{Source (Darija)} & \textbf{Reference (MSA)} & \textbf{Qwen} & 
\textbf{Adab} & \textbf{Llama-3.2} & \textbf{AraT5} \\
\hline
\textarabic{كاين بزاف ناس} & \textarabic{يوجد الكثير من الناس} & \textarabic{هناك الكثير من الناس} & \textarabic{يوجد الكثير من الناس} & \textit{(empty output)} & \textarabic{هناك الكثير من الناس} \\
\hline
\textarabic{غدوة نروحو للبحر} & \textarabic{غدا سنذهب الى البحر} & \textarabic{نجدوا الذهاب الى البحر} & \textarabic{سنذهب الى البحر غدا} & \textarabic{سنذهب الى الشاطئ غدا} & \textarabic{غدا سنذهب الى البحر} \\
\hline
\textarabic{نهار كامل وأنا نجري باش نكمل الخدمة، و مع التالي ديراكتور قالي عاودها من اللول} & \textarabic{عملت طوال اليوم لاكمل مهمتي، وفي النهاية طلب مني المدير ان اعيد العمل من جديد} & \textarabic{كانت يوم كامل وانا اعمل لمواصلة الخدمة، وفيما يلي توجيهات مديرني تابعتها من جديد} & \textarabic{طوال اليوم اركض لانهاء عملي ثم اعاود العمل من جديد} & \textit{(empty output)} & \textarabic{طوال اليوم وانا اجري لاكمل العمل مع التالي موظف آخر اعادها من الاول} \\
\hline
\textarabic{الطفل الصغير كي يشوف باباه راجع من الخدمة يفرح ويجري يعنقو} & \textarabic{عندما يرى الطفل الصغير والده عائدا من العمل يفرح ويجري لمعانقته} & \textarabic{تفرح الطفل الصغير ويجري ويقبل عندما يعود ابيه من العمل} & \textarabic{الطفل الصغير عندما يرى والده يعود من العمل يفرح ويصرخ} & \textarabic{الطفل الصغير عندما يرى ابي يعود من العمل يفخر ويركض يصرخ} & \textarabic{الطفل الصغير عندما يرى والده عائدا من العمل يفرح ويجرى ليعنقوه} \\
\hline
\textarabic{لناس ولات تستعمل التيليفون بزاف، حتى كي يكونو قاعدين مع بعض ما يهدروش} & \textarabic{اصبح الناس يستخدمون الهاتف كثيرا، هم لا يتحدثون حتى عندما يجلسون معا} & \textarabic{ليس للناس استخدام الهاتف دائما، حتى عندما يجلسون معا يضيعون الوقت} & \textarabic{اصبح الناس يستخدمون الهاتف كثيرا حتى عندما يكونون جالسين مع بعض لا يتحدثون} & \textarabic{اصبحت الناس يستخدمون التلفاز كثيرا حتى عندما يجلسون مع بعضهم ما يفعلون} & \textarabic{الناس اصبحت تستخدم الهاتف كثيرا حتى عندما يكونون جالسين مع بعضهم لا يتحدثون} \\
\hline
\end{tabular}%
    }
\end{table}

\begin{multicols}{2}
\section{Conclusion}
We introduced TARJMAN, a corpus of 35,287 Algerian Darija--MSA sentence pairs (206,670 Darija and 214,617 MSA whitespace tokens, measured on the text before preprocessing). It was built from a crowdsourcing platform, public online text, existing academic resources, and translations by the authors, and about 90\% of the pairs are human-translated. We described the preprocessing applied to Darija text, including Arabizi transliteration and normalization, and tested two normalization steps on a 5,000-pair subset with three of the models. The effect of these steps depended on the model, and we kept both in the final pipeline.

We fine-tuned four models on an 80/10/10 split of the corpus. AraT5 obtained the highest scores on the test set (BLEU 18.07, ChrF 40.31, ChrF++ 37.95), and Adab was very close (BLEU 17.81, ChrF 40.18, ChrF++ 37.94). The two general-purpose instruction-tuned models, Qwen2-7B-Instruct and Llama-3.2-3B-Instruct, scored much lower (BLEU 3.35 and 4.37). The gap between AraT5 and Adab is small and comes from single runs, so we do not claim that one is better than the other. TARJMAN gives researchers a larger resource for Algerian Darija translation than the existing Algerian--MSA parallel data we are aware of, and the results provide baselines for future comparison. The corpus is released under the CC BY-NC 4.0 license, which restricts commercial use.

This work has limitations. The corpus was reviewed by Algerian speakers of Darija but not professional translators or linguists, and no inter-annotator agreement was measured. Evaluation uses automatic metrics only, and no human evaluation was carried out. Future work includes a human evaluation of the outputs, and a broader comparison of models.

\section*{Acknowledgment}

This work was carried out as a project for the Natural Language Processing course at the National Higher School of Artificial Intelligence, Algiers, Algeria.

\end{multicols}

\bibliographystyle{apalike-tc}
\bibliography{ref}
\clearpage
\end{document}